\documentclass[10pt,twocolumn,letterpaper]{article}

\usepackage{cvpr}
\usepackage{tikz}
\usetikzlibrary{arrows.meta,calc,decorations.markings}
\usepackage{fontawesome5}

\usepackage{placeins}

\definecolor{cvprblue}{rgb}{0.21,0.49,0.74}
\usepackage[pagebackref,breaklinks,colorlinks,allcolors=cvprblue]{hyperref}
\def\confName{CVPR}
\def\confYear{2027}

\title{Learning Visual Navigation Policies through Differentiable Motion Prediction}
\newcommand{\subtitle}[1]{{\noindent}{\textbf{#1}}}
\author{
Longrui Yang$^{1,5}$ \quad
Nianjin Ye$^{1}$ \quad
Zhenyu Hou$^{3}$ \quad
Bo Yang$^{4}$ \\
Bingling Huang$^{4}$ \quad
Yang Ren$^{2}$ \quad
Lei Hao$^{1}$ \quad
Lanpeng Jia$^{1}$ \\[0.5em]
\small $^{1}$Sichuan Changhong Electric Co., Ltd. \quad
$^{2}$School of Aeronautics and Astronautics, Sichuan University \\
\small $^{3}$Huzhou Institute of Zhejiang University \quad
$^{4}$University of Electronic Science and Technology of China \\
\small $^{5}$Nanyang Technological University \\[0.4em]
{\tt\small longrui001@e.ntu.edu.sg, nianjin.ye@changhong.com}
}

\begin{document}
\makeatletter
\let\cvprtitlewithoutteaser\@maketitle
\renewcommand{\@maketitle}{%
  \cvprtitlewithoutteaser
  \par\noindent\begin{minipage}{\textwidth}
    \centering
        \captionsetup{type=figure}
    \includegraphics[width=\linewidth]{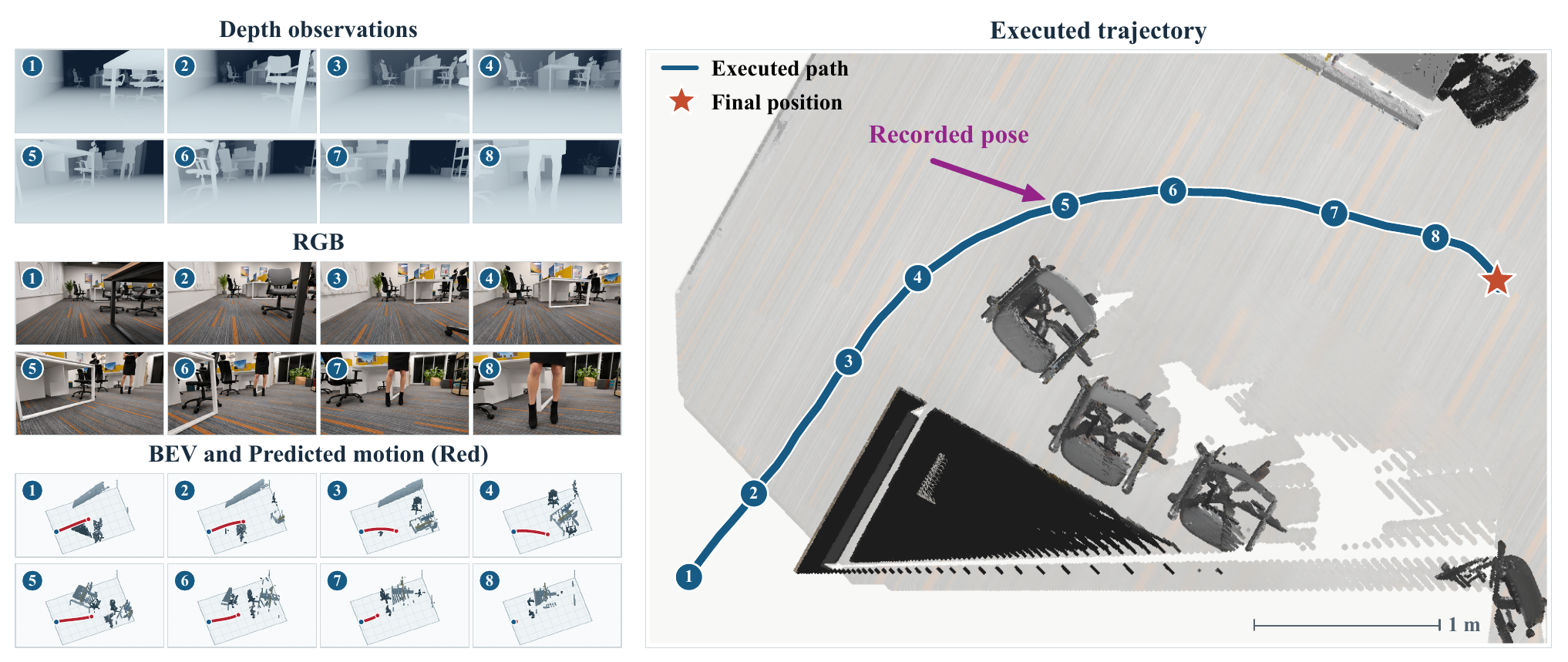}
% \caption{\textbf{Closed-loop PointGoal navigation.} The blue curve shows the executed path and the star marks the final robot position. Each numbered pose pairs synchronized depth and RGB views with a local bird's-eye view where the red curve shows the execution response predictor's forecast under the policy's command sequence. We relit the RGB views with ImageGen for visualization.}
\caption{\textbf{Closed-loop visual navigation.}
The blue curve on the right traces the robot's executed path, and the
star marks its final position. Eight numbered markers identify recorded
poses along the path. For each marker, the panels on the left show the
corresponding depth frame, synchronized RGB view, and local bird's-eye
view (BEV). The red curve in each BEV shows the future trajectory
forecast by the execution response predictor from that pose, given the
command sequence generated by the visual navigation policy. The RGB
views were relit with ImageGen for visualization.}
    \label{fig-navigation-teaser}
  \end{minipage}\par\vspace{0.6\baselineskip}%
}
\makeatother
\maketitle

\begin{abstract}
Quadruped navigation requires velocity commands that account for the execution response of the robot and its locomotion controller. We learn compact visual navigation policies through a differentiable motion predictor trained on recorded execution. The predictor maps measured states and candidate commands to future planar poses and body velocities. During offline imitation learning, it remains frozen while trajectory, footprint-aware safety, and reference endpoint losses update the policy through predicted motion. The policy combines depth, a local goal, recent commands, and causal motion history to generate forward-velocity and yaw-rate sequences.
Evaluations on simulated trajectories and held-out Unitree Go2 recordings show improved prediction over analytic SE(2) integration. Closed-loop evaluation on 1,500 matched simulation episodes compares our framework with analytic-integration training and navigation baselines. On Cluttered-Hard, training through the learned predictor improves the in-goal rate from 92.93\% to 95.20\%.
The deployed navigation model contains 5.39 million parameters and averages 12.00 ms per complete inference call on a Jetson Orin NX. We further deploy the policy on a physical Unitree Go2 through its existing locomotion controller.
\end{abstract}

\section{Introduction}
\label{sec:intro}

Visual navigation requires a robot to infer traversable motion from onboard observations and execute it toward a goal~\cite{mr_mosu2}. Classical planning and predictive control connect geometry to action through explicit motion models and feasibility constraints~\cite{mr_dwa,mr_bansal}. Learned navigation policies use transferable visual representations and generative trajectory models~\cite{mr_vint,mr_nomad,mr_navdp,mr_xnavdp}, while differentiable geometric planners train from navigation costs~\cite{mr_iplanner,mr_viplanner}. The effectiveness of these decisions also depends on how the robot physically executes the planned motion.

For quadrupeds, a locomotion controller converts high-level velocity commands into motion whose response depends on the current state, recent commands, and proprioceptive history. A small positive forward command may produce little displacement, while reducing a command may not immediately stop the robot. Learned-model trajectory optimization and history-based adaptation demonstrate the value of accounting for these execution dynamics~\cite{mr_sukhija,mr_rma}. This command--execution gap affects both obstacle avoidance and terminal behavior. A geometrically feasible path can be poorly tracked, and entering a goal region does not ensure that the robot will remain there. Command supervision alone does not explicitly constrain the resulting physical trajectory, while waypoint supervision can omit the response of the particular robot--controller pair.

Learned dynamics and differentiable control provide a way to connect actions to future states and propagate task objectives through predicted motion~\cite{mr_pilco,mr_dpc,mr_diffmpc}. Related approaches demonstrate policy learning through differentiable models for visual flight and perceptive legged control~\cite{mr_diffphysflight,mr_diffloco,mr_residualdiff}. We apply this principle to visual navigation through a learned model of an existing quadruped controller's execution response.

Our framework first learns an execution response predictor from recorded commands and robot motion. Given the measured state and a candidate command sequence, the predictor forecasts future planar poses and body velocities. We then freeze its parameters and train the visual policy offline by differentiating navigation objectives through the predicted rollout. Demonstration trajectories, footprint-aware obstacle penalties, and reference endpoint objectives thereby supervise the motion that the policy's commands are predicted to produce.

The policy combines depth observations, a local goal, recent commands, and features from a pretrained causal motion-history encoder to generate forward-velocity and yaw-rate sequences. At deployment, the existing locomotion controller executes a short command prefix before the policy replans from updated observations. The execution predictor is used only during training, allowing compact navigation inference on a Jetson Orin NX.

We evaluate motion prediction on simulated trajectories and held-out Unitree Go2 recordings, followed by closed-loop navigation on 1,500 matched simulation episodes. The navigation comparison includes policies trained through the learned predictor or analytic SE(2) integration, together with established baselines. Both training variants use causal motion history and the same locomotion controller. We report in-goal rate, collision episodes, and endpoint error, and further deploy the policy on a physical Unitree Go2.

Our contributions are
\begin{itemize}
    \item A framework for offline visual navigation learning through a frozen execution response predictor, allowing task objectives on predicted physical motion to update a command-generating policy.

    \item A training objective combining demonstration trajectory supervision, footprint-aware obstacle penalties, reference endpoint objectives, and direct command supervision, with causal motion and joint-history conditioning for the policy.

    \item A compact navigation implementation evaluated through motion-prediction benchmarks, matched closed-loop simulation comparisons, and physical Go2 deployment on a Jetson Orin NX.
\end{itemize}
\section{Related Work}
\label{sec:related}

\subsection{Learning-based visual navigation}
Learned navigation policies map onboard observations to local motion, from general navigation models that predict normalized waypoints~\cite{mr_gnm,mr_vint} to diffusion policies over multimodal trajectories~\cite{mr_nomad,mr_navdp,mr_xnavdp} and imperative planners trained on differentiable geometric and semantic costs~\cite{mr_iplanner,mr_viplanner}. These methods output waypoints or paths that a separate tracker converts into commands, so the robot's execution response stays outside training. On agile legged robots, planners that ignore low-level tracking error can fail~\cite{mr_abs}. Legged systems instead learn locomotion and local navigation end-to-end~\cite{mr_rudin_navskills}, train high-level policies with learned locomotion controllers in simulation~\cite{mr_anymal_parkour,mr_wheeledlegged}, or use proprioception to detect obstacles and terrain that vision misses~\cite{mr_fu_coupling}. We keep an existing velocity-command controller fixed, learn how it executes commands from recorded motion, and train a depth-based policy offline on the motion its commands are predicted to produce.

\subsection{Learned motion models for planning and control}
Classical local planners select commands with a prescribed motion model~\cite{mr_dwa}, and hybrid systems pair learned components with optimal control~\cite{mr_bansal,mr_songmpc}. Learned dynamics models support sampling-based model-predictive control~\cite{mr_mppi_learned,mr_nagabandi,mr_pets}, gradient-based trajectory optimization~\cite{mr_sukhija}, and navigation planning with action-conditioned predictive models~\cite{mr_badgr,mr_nwm}. Closest to our predictor, forward dynamics models of legged and wheeled-legged robots with their locomotion controllers predict future poses from the robot's state and candidate commands, and score sampled commands in online model-predictive planners~\cite{mr_kim_fdm,mr_perceptivefdm,mr_racer}. These methods query the learned model at decision time. We use the learned execution response only during training as a frozen differentiable module, and deployment requires neither the predictor nor online optimization.

\subsection{Policy learning through differentiable models}
A differentiable model lets task objectives supervise a policy through predicted rollouts, as in model-based policy search and value-gradient reinforcement learning~\cite{mr_pilco,mr_svg,mr_dreamer}, differentiable predictive control~\cite{mr_diffmpc,mr_dpc}, and policy learning with differentiable simulators or learned-model gradients~\cite{mr_diffphysflight,mr_diffloco,mr_residualdiff,mr_dmo}. The quality of these gradients depends on the dynamics~\cite{mr_suh_diffsim}. For navigation, gradients typically pass through fixed kinematic models: a unicycle model for relabeling navigation data~\cite{mr_mbra}, a robot kinematic model in imperative planning~\cite{mr_ikap}, or a point-mass surrogate for quadruped swarms~\cite{mr_asymphysics}. Our analytic $\mathrm{SE}(2)$ baseline belongs to this family. We instead backpropagate through a predictor of the complete robot--controller response learned from recorded execution, combining demonstration tracking, footprint clearance, and terminal objectives without differentiable contact simulation.

\subsection{History-conditioned execution in legged robots}
Learned locomotion controllers track velocity commands~\cite{mr_legged_gym}, yet how a command is realized depends on payload, terrain, and recent motion. Legged controllers adapt to such variation from history through online system identification~\cite{mr_uposi}, latent estimates of environment parameters~\cite{mr_rma}, or history encoders distilled from privileged teachers~\cite{mr_lee_terrain,mr_miki_wild}. We keep the controller fixed and use causal history at the navigation level instead: a pretrained encoder summarizes recent motion and joint measurements for the visual policy.

\section{Method}
\label{sec:method}

\subsection{Problem Formulation and Overview}
\label{sec:formulation}

\begin{figure*}[t]
  \centering
  \input{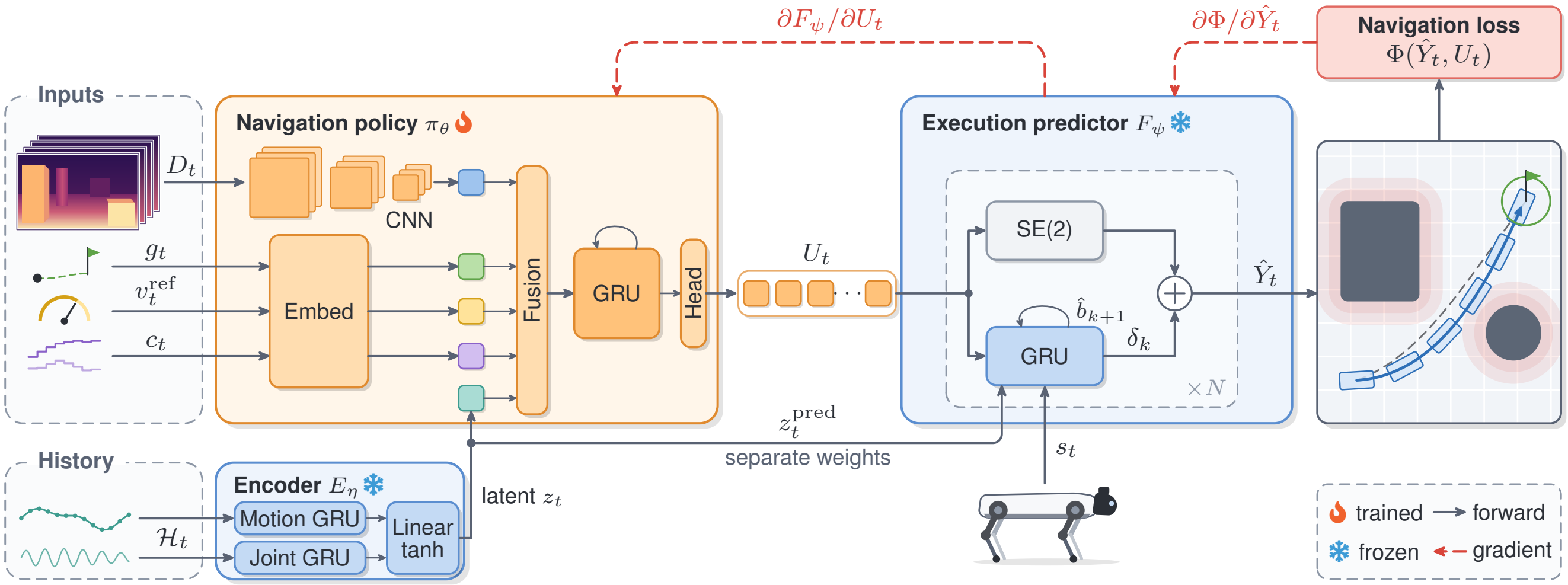}
  \caption{\textbf{Visual navigation through differentiable motion prediction.}
  The navigation policy $\pi_\theta$ combines depth $D_t$, the local goal $g_t$, recent commands $c_t$, and a causal history feature $z_t$ to generate a velocity-command sequence $U_t$. The reference-speed branch $v_t^{\mathrm{ref}}$ is optional and used only in the speed-conditioned extension. The frozen history-conditioned execution response predictor $F_\psi$ uses the measured state $s_t$, the commands $U_t$, and the causal motion and joint histories $\mathcal H_t$ to predict planar poses and body velocities $\widehat Y_t$. The pose update composes an analytic $\mathrm{SE}(2)$ step with a learned residual. The navigation loss $\Phi$ uses the predicted footprints (blue), the demonstration (dashed), obstacle clearance (red), and the goal region (green). The dashed red arrows show the gradient from predicted execution through the frozen predictor to the policy.}
  \label{fig:framework}
\end{figure*}

Figure~\ref{fig:framework} shows the training framework with an optional reference-speed conditioning extension. The main navigation experiments use a fixed reference speed of $0.5\,\mathrm{m/s}$ and retain causal motion-history conditioning. The navigation policy uses a causal history encoder $E_\eta$ pretrained as part of a history-conditioned execution response predictor. The execution response predictor used in this configuration encodes the same motion and joint histories through its own encoder. During policy training, the predictor and the policy's history encoder remain fixed, and the navigation objective updates the policy through the predicted rollout. The fixed-speed closed-loop comparison also uses a history-conditioned navigation policy, and its learned execution response predictor uses the current-state interface described in Sec.~\ref{sec:predictor}.

At decision time $t$, the robot receives a stack of causal depth observations $D_t$, a local goal $g_t\in\mathbb R^{2}$ expressed in its current body frame, and recent velocity commands $c_t$. In the speed-conditioned extension, the policy additionally receives a variable reference speed $v_t^{\mathrm{ref}}$. Available proprioception comprises measured planar body velocity $b_t$, joint positions $q_t$, joint velocities $\dot q_t$, and an availability indicator $m_t$. We write $s_t=(b_t,q_t,\dot q_t,m_t)$ for the current state and $\mathcal H_t$ for the motion and joint histories available at decision time. The policy generates a finite command sequence
\begin{equation}
 \begin{aligned}
 U_t&=\pi_\theta(D_t,g_t,c_t,z_t),\\
 z_t&=E_\eta(\mathcal H_t),\\
 U_t&=(u_{t,0},\ldots,u_{t,N-1}),\\
 u_{t,k}&=(v_{t,k}^{\mathrm{cmd}},\omega_{t,k}^{\mathrm{cmd}}).
 \end{aligned}
 \label{eq:policy_interface}
\end{equation}
An existing low-level locomotion controller executes the commands. We express predicted poses in the body frame at the current decision time, where the initial pose is $\widehat T_{t,0}=I$ in $\mathrm{SE}(2)$.

\subsection{Visual Navigation Policy}
\label{sec:policy}

The visual navigation policy maps depth observations, a local goal, and recent motion context to a sequence of velocity commands. We clip and normalize eight depth frames and stack them along the channel dimension. A convolutional encoder extracts spatial features, and adaptive spatial pooling retains a coarse representation of the obstacle layout before projection. A separate multilayer perceptron encodes the normalized local goal.

The policy concatenates the depth and goal features with the causal history representation $z_t$. At the first fusion layer, it adds a linear projection of the recent commands.
\begin{equation}
\begin{aligned}
a_t &= W_f \operatorname{concat}\!\bigl(
        \phi_D(D_t), \phi_g(g_t), z_t
      \bigr) + b_f \\
    &\quad + W_c c_t,
\end{aligned}
\label{eq:policy_fusion}
\end{equation}
where $c_t$ contains ten recent forward-velocity and yaw-rate command pairs with zero padding for unavailable entries. In the speed-conditioned extension, an additional projection $W_v\bar v_t^{\mathrm{ref}}$ of the normalized reference speed is added to $a_t$. The fixed-speed policy uses the depth, goal, and history features together with the recent-command projection $W_c c_t$ and a fixed forward-command bound. Normalization, nonlinear activations, and a projection transform $a_t$ into a shared feature $f_t$.

At each prediction step $k$, a recurrent decoder combines $f_t$ with a learned step embedding $e_k$. The decoder state predicts two values that are mapped to bounded forward-velocity and yaw-rate commands.
\begin{align}
  d_{t,k} &= \operatorname{GRU}_{\mathrm{dec}}(f_t + e_k, d_{t,k-1}), \\
  v_{t,k}^{\mathrm{cmd}} &= v_{\min} + (v_{\max} - v_{\min})\sigma(r_{t,k}^{v}), \\
  \omega_{t,k}^{\mathrm{cmd}} &= \omega_{\max}\tanh(r_{t,k}^{\omega}),
  \label{eq:command_bounds}
\end{align}
where $(r_{t,k}^{v}, r_{t,k}^{\omega})$ are predicted from $d_{t,k}$. In the speed-conditioned extension, the reference speed conditions command generation. The output bounds constrain the commands sent to the locomotion controller.

\subsection{Differentiable Execution Response Prediction}
\label{sec:predictor}
The history-conditioned execution response predictor maps the measured state, the candidate commands, and the causal motion and joint histories to a rollout of planar poses and body velocities.
\begin{equation}
 \widehat Y_t
 =(\widehat{\mathcal T}_t,\widehat{\mathcal B}_t)
 =F_\psi(s_t,U_t,\mathcal H_t),
 \label{eq:predictor_interface}
\end{equation}
where $\widehat{\mathcal T}_t=(\widehat T_{t,1},\ldots,\widehat T_{t,N})$ contains relative planar poses and $\widehat{\mathcal B}_t$ contains predicted body velocities. The step duration $\Delta t$ accompanies each command in the predictor input. The current-state variant uses the interface $F_\psi(s_t,U_t)$ with the same pose and velocity outputs.

The predictor uses an analytic motion step with a learned recurrent correction. An initial-state encoder uses the first command and its duration, the measured body velocity, the normalized joint state, and joint availability. We replace missing joint measurements with their training mean before normalization and retain the availability indicator. The history-conditioned predictor computes a separate code $z_t^{\mathrm{pred}}$ from $\mathcal H_t$. Two learned projections of this code are added to the initial hidden state and to the input embedding at each recurrent step, respectively.

At each rollout step, the recurrent dynamics model processes the command and its duration, the previous pose residual, and the previous body velocity. The first step uses the measured body velocity, and subsequent steps use the predicted velocity from the preceding step. The model predicts a local pose correction $\delta_{t,k}$ and a body-velocity estimate. The pose update follows
\begin{align}
 \widetilde T_{t,k+1}&=\widehat T_{t,k}\,\mathcal U(u_{t,k},\Delta t),\\
 \widehat T_{t,k+1}&=\widetilde T_{t,k+1}\,\mathcal R(\delta_{t,k}),
 \label{eq:residual_rollout}
\end{align}
where $\mathcal U$ integrates constant forward velocity and yaw rate using a unicycle model, and $\mathcal R$ forms a planar transform from the learned local translation and yaw correction. This composition accounts for execution deviations from commanded kinematic motion, including lateral displacement and transient turning response. The rollout remains differentiable with respect to the candidate command sequence.

\subsection{Causal Motion History Encoding}
\label{sec:history}
The history encoder $E_\eta$ uses two GRUs to encode motion and joint streams at their respective sampling rates. Tokens contain normalized measurements and availability flags, and unavailable tokens leave the hidden states unchanged. The final states are concatenated and projected to a bounded latent
\begin{equation}
\begin{aligned}
z_t &= E_\eta(\mathcal H_t) \\
    &= \chi_t \tanh\!\Bigl(
        W_z \operatorname{concat}\!\bigl(
            h_t^{\mathrm{motion}}, h_t^{\mathrm{joint}}
        \bigr) + b_z
    \Bigr),
\end{aligned}
\label{eq:history_latent}
\end{equation}
where $\chi_t$ indicates whether either stream has an available observation. Each GRU has a 64-dimensional state, and $z_t$ is 16-dimensional. The policy and predictor history encoders have separate parameters. All history observations are available at decision time, and future recordings supply supervision only.

\subsection{Learning through the Frozen Predictor}
\label{sec:frozen_training}
During navigation policy learning, we freeze the pretrained execution response predictor and the policy's causal history encoder, and optimize $\theta$ through the predicted rollout. Let $\Phi(\widehat Y_t,U_t)$ denote the navigation objective defined in Sec.~\ref{sec:loss}. For a training sample, the parameter gradient is
\begin{equation}
 \nabla_\theta\Phi
 =\left[
   \frac{\partial\Phi}{\partial\widehat Y_t}
   \frac{\partial\widehat Y_t}{\partial U_t}
   +\left.\frac{\partial\Phi}{\partial U_t}\right|_{\widehat Y_t}
  \right]\frac{\partial U_t}{\partial\theta}.
 \label{eq:frozen_gradient}
\end{equation}
The first term propagates supervision applied to the predicted rollout, and the second term captures supervision applied directly to the commands. The predictor weights stay fixed while the command derivative remains available for policy optimization.

At deployment, the robot computes the causal history representation and the command sequence. The existing locomotion controller executes a prefix of the sequence, and the policy replans from updated observations.

\subsection{Loss Design}
\label{sec:loss}

We first train the execution response predictor on recorded command sequences, using the corresponding relative planar poses and measured body velocities as targets. With the predictor frozen, we train the navigation policy with a weighted sum
\begin{equation}
  \Phi = \lambda_{\mathrm{traj}}\mathcal{L}_{\mathrm{traj}}
       + \lambda_{\mathrm{safe}}\mathcal{L}_{\mathrm{safe}}
       + \lambda_{\mathrm{term}}\mathcal{L}_{\mathrm{term}}
       + \lambda_{\mathrm{cmd}}\mathcal{L}_{\mathrm{cmd}},
  \label{eq:nav_objective}
\end{equation}
where the terms group trajectory tracking, safety, terminal behavior, and direct command supervision. Losses on predicted execution propagate through the frozen predictor to the policy.

\subtitle{Trajectory and safety.}
We supervise the shape and temporal alignment of the predicted trajectory against the valid reference and include a position term at the last valid reference step. To penalize unsafe motion, we query a local obstacle distance field using the robot footprint at predicted poses and at intermediate poses between them. The safety terms penalize insufficient clearance and accumulate predicted obstacle penetration along the rollout.

\subtitle{Terminal behavior and command supervision.}
For terminal windows in the speed-conditioned extension, we supervise remaining near the true endpoint with low translational and angular velocities derived from the predicted poses. The first-step command loss uses the reference speed for its forward target and the recorded yaw-rate command for its turning target. We taper the forward target near the goal when the reference reaches the true endpoint within the horizon. In the fixed-speed configuration, we use recorded commands for the first-step target and early yaw-rate supervision, and penalize commands outside the valid reference window.

\subsection{Data Processing}
\label{sec:data}

\subtitle{Execution labels.}
We align recorded commands with measured body motion and available proprioception using their timestamps. At each decision time, the current measurements define the initial state and the subsequent issued commands define the control input. The history-conditioned predictor also receives the motion and joint observations available at that time. The supervision consists of the corresponding measured planar poses, expressed relative to the initial body frame, and body velocities over the prediction window. Motion and joint inputs retain availability masks.

\subtitle{Navigation labels.}
For each navigation sample, we express the recorded path and its selected goal in the body frame at the decision time. The navigation goal may lie beyond the 5\,s supervision window. The terminal trajectory loss targets the last valid reference position within that window, which can differ from the navigation goal. For the speed-conditioned extension, we keep the path geometry and retime the trajectory for the requested speed. Each segment takes at least the time required to traverse its length at the reference speed and to execute its heading change under a yaw-rate limit. We unwrap the recorded headings and resample position and heading on the same rollout time grid.

\subtitle{Terminal and validity labels.}
A selected goal may be an intermediate point on the recorded route or the true episode endpoint. In the speed-conditioned extension, we apply a distance-based braking profile to references that end at the true endpoint. When a reference ends within the prediction horizon, its endpoint is the last valid tracking target and we mask the remaining slots from tracking. A separate parking mask applies to those remaining slots when the reference reaches the true endpoint within the horizon.
\section{Experiments}
\label{sec:experiments}

% Keep one wide figure per text page and reserve space for running text.
\setcounter{dbltopnumber}{1}
\renewcommand{\dbltopfraction}{0.75}

\subsection{Experimental Setup}
\label{sec-execution-prediction-effect}
% We evaluate closed-loop PointGoal navigation with Unitree Go2 in 20 indoor Isaac Sim scenes, with 10 Easy and 10 Hard scenes. Each group contains 750 single-goal routes, split equally between planar start-to-goal distances of 3--5\,m and 5--8\,m. Both policies use the same low-level locomotion controller and a fixed reference speed of 0.5\,m/s. Each policy predicts 25 commands at intervals of 0.2\,s, corresponding to a 5\,s prediction horizon. The robot executes three commands before replanning and switches to one command within 1\,m of the goal. Forward speed is capped at 0.5\,m/s and yaw rate is bounded by $\pm 1.2\,\mathrm{rad/s}$. The main evaluation allows 120\,s for first entry into the 0.5\,m goal region and continues for up to 3\,s after entry. For training, we record executed motion, commands, joint states, and onboard depth as the Go2 follows precomputed A* paths in simulated obstacle scenes. The training split contains 8,746 episodes and 1,130,329 five-second windows. Of these episodes, 8,070 cover 13 payload configurations with masses from 0 to 4\,kg and varying mounting positions, and 676 include obstacles 5--30\,cm high. Each policy is trained on eight NVIDIA GeForce RTX~5090 GPUs.
% \par
We evaluate closed-loop PointGoal navigation with a simulated Unitree Go2 quadruped in 20 indoor Isaac Sim scenes, comprising 10 Easy and 10 Hard scenes. Each policy is trained on eight NVIDIA GeForce RTX~5090 GPUs.
\par

\subsection{Model Size and Inference Latency}
\label{sec:computational_efficiency}
\begin{figure}[!t]
  \centering
  \includegraphics[width=\linewidth]{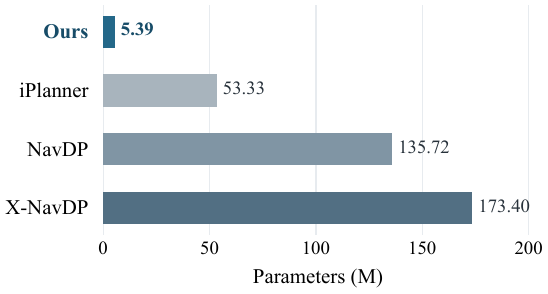}
  \caption{\textbf{Model parameter counts.}}
  \label{fig:model_parameters}
\end{figure}

Figure~\ref{fig:model_parameters} presents the model parameter counts. We measure inference latency on a Jetson Orin NX in MAXN mode, using batch size 1. After 20 warm-up iterations, we time 100 inference calls by cycling through 24 saved input samples. Table~\ref{tab:nx_inference_latency} reports the mean latency of the complete inference call and its two measured components.

\begin{table}[!ht]
  \centering
  \small
  \setlength{\tabcolsep}{3pt}
  \renewcommand{\arraystretch}{1.15}
  \caption{\textbf{Inference latency on Jetson Orin NX.} Mean latency over 100 inference calls after 20 warm-up iterations, with batch size 1. Only inference is timed.}
  \label{tab:nx_inference_latency}
  \begin{tabular}{@{}p{0.72\columnwidth}r@{}}
    \toprule
    Component & Mean (ms) \\
    \midrule
    Causal motion history encoding ($E_\eta$) and history assembly & 1.81 \\
    Visual navigation policy ($\pi_\theta$, TensorRT) & 7.17 \\
    \midrule
    \textbf{Ours (complete inference)} & \textbf{12.00} \\
    \bottomrule
  \end{tabular}
\end{table}

The complete inference call includes causal motion history encoding, history assembly, visual navigation policy execution, host--device data transfers, and output validity checks. Consequently, its latency exceeds the sum of the two component timings. Only inference is timed, and sensor acquisition, depth preprocessing, localization, ROS communication, visualization, and robot control are excluded. These measurements characterize model inference latency rather than end-to-end navigation latency or control update frequency.

\begin{figure*}[t] \centering \includegraphics[width=\textwidth]{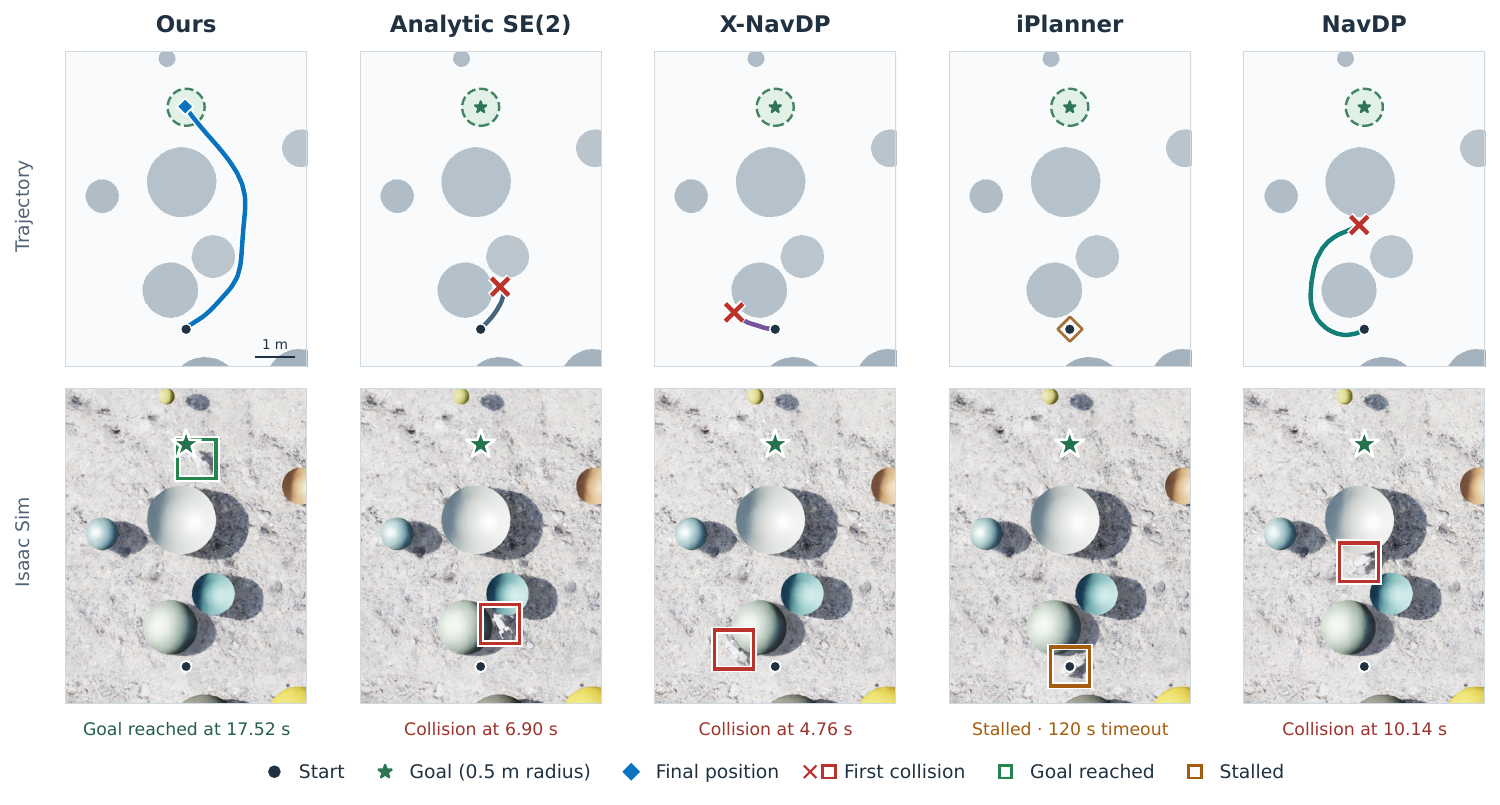} \caption{\textbf{Qualitative comparison on Cluttered-Hard.} All methods share the obstacle layout, start, and goal. The top row shows executed trajectories, and the bottom row shows Isaac Sim views at goal entry, first collision, or timeout, marked by green, red, or orange boxes. All panels share the crop, orientation, and scale.} \label{fig:cluttered_hard_comparison} \end{figure*} \subsection{Motion Prediction in Simulation}
We compare analytic $\mathrm{SE}(2)$ integration with current-state and history-conditioned predictors on held-out Isaac simulation trajectories. All methods receive identical recorded command sequences and predict 10\,s of motion using 100 steps at intervals of 0.1\,s. Both learned variants correct the analytic step recurrently, with the history-conditioned variant additionally using past motion and joint measurements.

% Table~\ref{tab:sim_motion_prediction} reports the results for general and low-speed motion. Adding causal history reduces position RMSE by 10.0\% on general motion and 19.7\% on low-speed motion. The history-conditioned variant also reduces position and yaw errors at each of the five centered payload masses in the general-motion test set.
Table~\ref{tab:sim_motion_prediction} shows that the current-state predictor reduces position RMSE from 63.24 to 9.08\,cm on general motion and from 118.27 to 4.62\,cm on low-speed motion. The analytic baseline's large low-speed position error, despite a yaw MAE of $0.96^\circ$, is consistent with accumulated translation discrepancies. Causal history further reduces position RMSE by 10.0\% and 19.7\%, respectively, and lowers both position and yaw errors at all five centered payload masses.

\begin{table}[!ht]
  \centering
  \small
  \setlength{\tabcolsep}{2pt}
  \renewcommand{\arraystretch}{1.10}
  \caption{\textbf{Motion prediction in Isaac simulation.}
  Each entry reports 10\,s planar position RMSE (cm) and yaw MAE ($^\circ$).
  Both learned predictors use a 0.1\,s prediction step.
  The centered payload rows are subsets of the general-motion test set.
  All methods are evaluated on the same windows within each row.}
  \label{tab:sim_motion_prediction}
  \begin{tabular*}{\columnwidth}{@{\extracolsep{\fill}}lrccc@{}}
    \hline
    Test subset & Windows & SE(2) & \shortstack{Current\\state} & \shortstack{With\\history} \\
    \hline
    General motion   & 8,424  & 63.24/6.86  & 9.08/1.49 & \textbf{8.17/1.37} \\
    Low-speed motion & 15,600 & 118.27/0.96 & 4.62/0.38 & \textbf{3.71/0.36} \\
    \hline
    \multicolumn{5}{@{}l}{\textit{General motion by centered payload}} \\
    0\,kg   & 648 & 50.40/4.34 & 8.68/1.26  & \textbf{8.24/1.15} \\
    1.5\,kg & 648 & 51.89/4.25 & 8.41/1.43  & \textbf{7.54/1.23} \\
    2\,kg   & 648 & 53.69/4.45 & 8.34/1.40  & \textbf{8.08/1.39} \\
    3\,kg   & 648 & 59.01/6.34 & 9.28/1.51  & \textbf{8.17/1.43} \\
    4\,kg   & 648 & 69.65/9.04 & 10.11/1.62 & \textbf{8.73/1.44} \\
    \hline
  \end{tabular*}
\end{table}

\subtitle{Friction.}
Table~
\ref{tab:sim_friction} compares friction coefficients of 0.4, 0.9, and 1.4 on the development sets of single-seed models trained with additional simulated motion data. History reduces position RMSE and yaw MAE in all nine combinations of friction and motion set. Low-speed position improvements range from 3.8\% to 22.9\%, and mixed-motion yaw MAE decreases by $0.11^\circ$--$0.18^\circ$, showing that the benefit varies across contact conditions.

\begin{table}[!ht]
  \centering
  \small
  \setlength{\tabcolsep}{3pt}
  \renewcommand{\arraystretch}{1.12}
  \caption{\textbf{Motion prediction across simulated friction conditions.}
  Entries report planar position RMSE (cm) and yaw MAE ($^\circ$) for
  10\,s predictions using 100 steps at intervals of 0.1\,s. Each friction coefficient has 2,808 general-motion,
  5,200 low-speed, and 4,680 mixed-motion windows.}
  \label{tab:sim_friction}
  \begin{tabular*}{\linewidth}{@{\extracolsep{\fill}}clcc@{}}
    \hline
    Friction & Motion set & Current state & With history \\
    \hline
    0.4 & General   & 7.84/1.42 & \textbf{7.01/1.31} \\
        & Low speed & 4.47/0.37 & \textbf{4.30/0.33} \\
        & Mixed     & 9.06/1.66 & \textbf{8.54/1.55} \\
    \hline
    0.9 & General   & 6.89/1.20 & \textbf{5.99/1.05} \\
        & Low speed & 4.46/0.36 & \textbf{3.64/0.34} \\
        & Mixed     & 9.69/1.60 & \textbf{9.04/1.44} \\
    \hline
    1.4 & General   & 8.04/1.48 & \textbf{6.81/1.30} \\
        & Low speed & 4.84/0.39 & \textbf{3.73/0.36} \\
        & Mixed     & 9.39/1.78 & \textbf{8.53/1.60} \\
    \hline
  \end{tabular*}
\end{table}

\subsection{Motion Prediction on Real-Robot Recordings}
We evaluate the predictor offline on held-out Unitree Go2 recordings. Both methods receive the same command sequences derived from the logs, and we compare their predicted poses with the trajectories estimated by fused visual odometry. The learned execution response predictor combines the analytic SE(2) step with a recurrent correction and was fine-tuned on real-robot data.

Table~\ref{tab:real_motion_prediction} reports the full validation split and the subset recorded with an added payload. Relative to analytic SE(2), the learned predictor reduces mean 5\,s position error by 42.3\% on the full split and by 39.9\% on the payload subset. The recording metadata identifies the presence of the added load, with its mass unrecorded.

% \begin{table}[!ht]
%   \centering
%   \footnotesize
%   \setlength{\tabcolsep}{3pt}
%   \caption{\textbf{Offline motion prediction on Go2 recordings.}
%   Position is the mean planar endpoint error (cm), and yaw is the mean absolute angular error ($^\circ$). The payload subset is included in the full validation split.}
%   \label{tab:real_motion_prediction}
%   \begin{tabular}{lc rr rr}
%     \hline
%     & & \multicolumn{2}{c}{Position (cm)} & \multicolumn{2}{c}{Yaw ($^\circ$)} \\
%     Subset & Predictor & 1\,s & 5\,s & 1\,s & 5\,s \\
%     \hline
%     All (3,991) & SE(2) & 8.34 & 63.84 & 7.79 & 23.23 \\
%     & Learned & \textbf{4.59} & \textbf{36.84} & \textbf{5.05} & \textbf{14.70} \\
%     Payload (291) & SE(2) & 6.94 & 37.67 & 8.98 & 12.43 \\
%     & Learned & \textbf{4.60} & \textbf{22.62} & \textbf{4.01} & \textbf{9.98} \\
%     \hline
%   \end{tabular}
% \end{table}

\begin{table}[!ht]
  \centering
  \small
  \renewcommand{\arraystretch}{1.12}
  \caption{\textbf{Offline motion prediction on Go2 recordings.}
  Position is the mean planar endpoint error (cm), and yaw is the mean
  absolute angular error ($^\circ$). The payload subset is included in
  the full validation split.}
  \label{tab:real_motion_prediction}
  \begin{tabular*}{\linewidth}{@{\extracolsep{\fill}}lcrrrr@{}}
    \hline
    & & \multicolumn{2}{c}{Position (cm)}
      & \multicolumn{2}{c}{Yaw ($^\circ$)} \\
    Subset & Predictor & 1\,s & 5\,s & 1\,s & 5\,s \\
    \hline
    All (3,991) & SE(2) & 8.34 & 63.84 & 7.79 & 23.23 \\
    & Learned & \textbf{4.59} & \textbf{36.84}
              & \textbf{5.05} & \textbf{14.70} \\
    Payload (291) & SE(2) & 6.94 & 37.67 & 8.98 & 12.43 \\
    & Learned & \textbf{4.60} & \textbf{22.62}
              & \textbf{4.01} & \textbf{9.98} \\
    \hline
  \end{tabular*}
\end{table}

% Queue the final wide figure early; subsection order is unchanged.
\begin{figure*}[t]
  \centering
  % BEV panels use cropped original plots and unboxed vector labels.
  % The original control panels are unchanged.
  \begin{subfigure}[t]{0.24\textwidth}
    \centering
    \includegraphics[width=\linewidth]{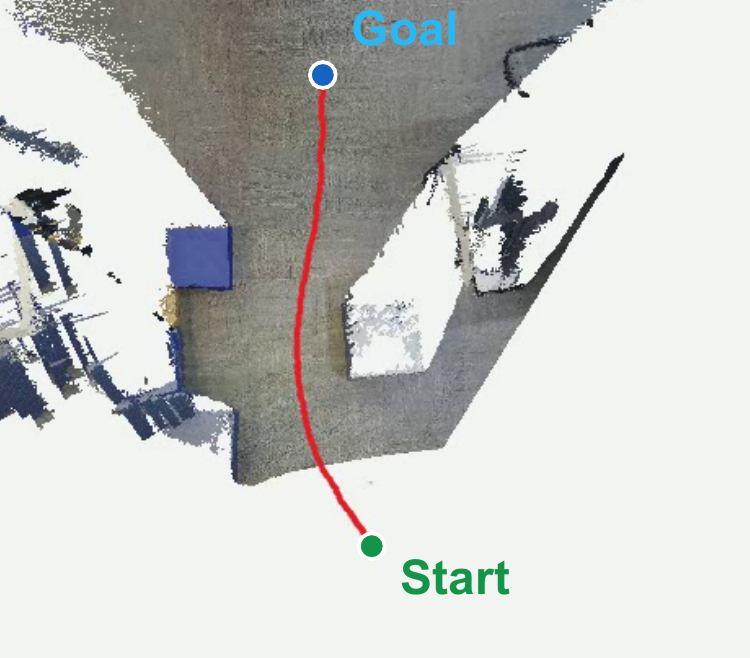}
    \caption{Trial 1: trajectory}
  \end{subfigure}\hfill
  \begin{subfigure}[t]{0.24\textwidth}
    \centering
    \includegraphics[width=\linewidth,trim={434.29bp 0bp 0bp 38bp},clip]{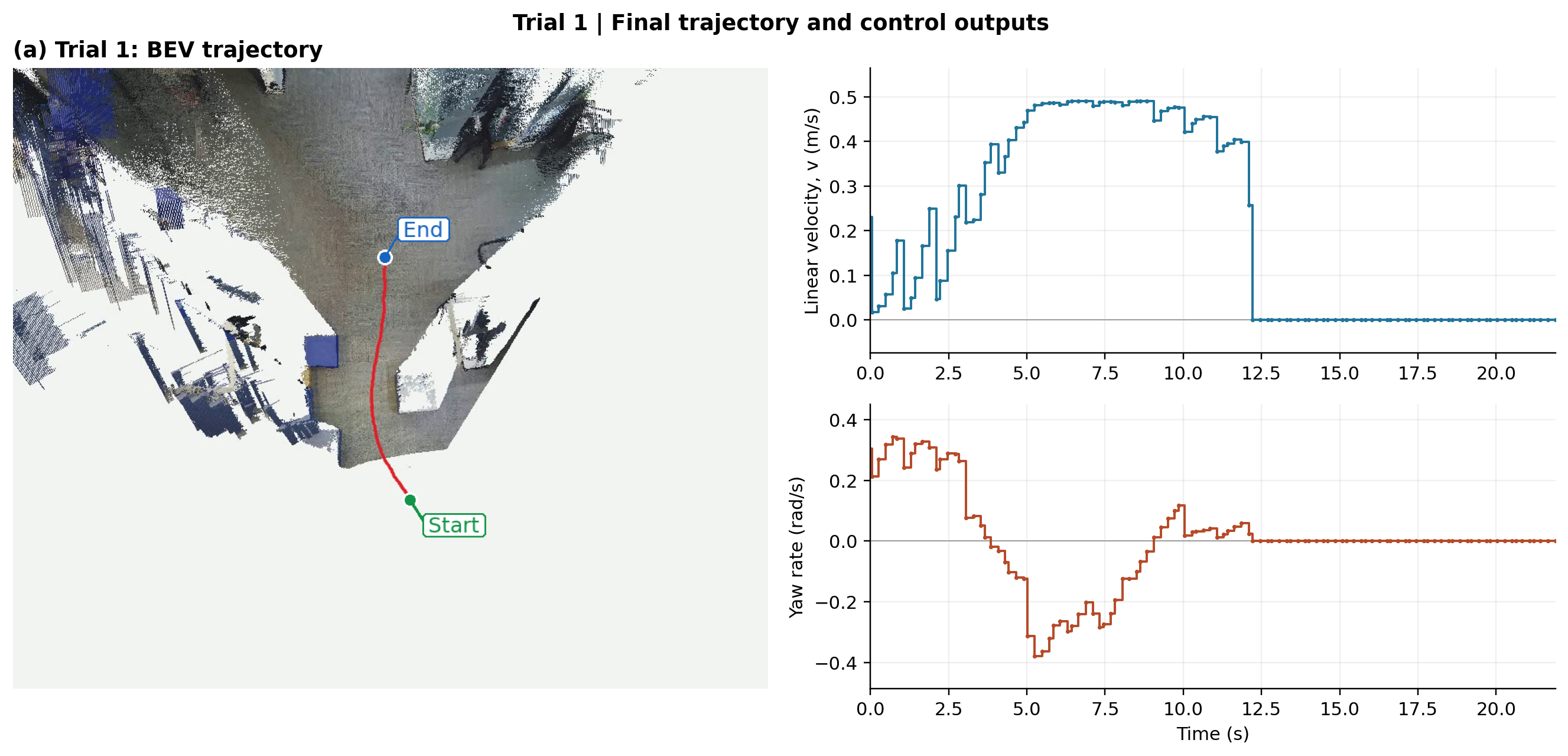}
    \caption{Trial 1: controls}
  \end{subfigure}\hfill
  \begin{subfigure}[t]{0.24\textwidth}
    \centering
    \includegraphics[width=\linewidth]{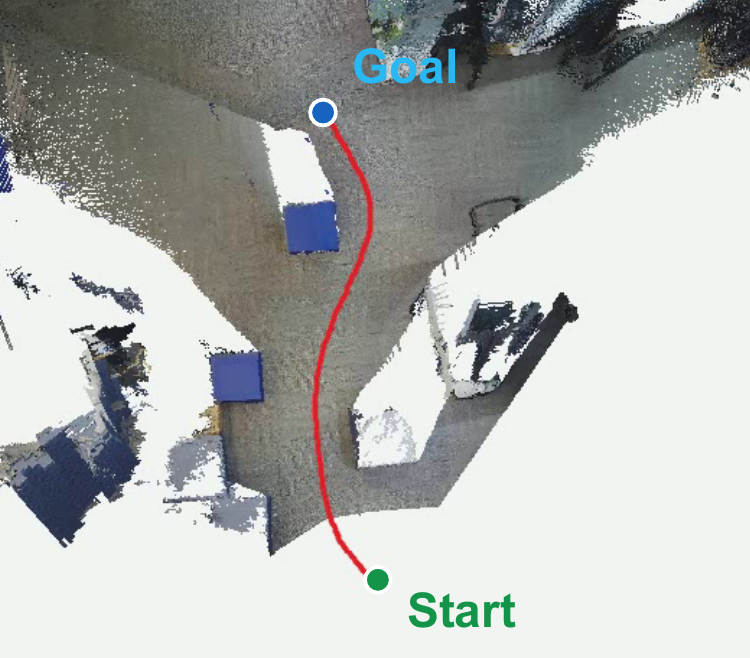}
    \caption{Trial 2: trajectory}
  \end{subfigure}\hfill
  \begin{subfigure}[t]{0.24\textwidth}
    \centering
    \includegraphics[width=\linewidth,trim={434.29bp 0bp 0bp 38bp},clip]{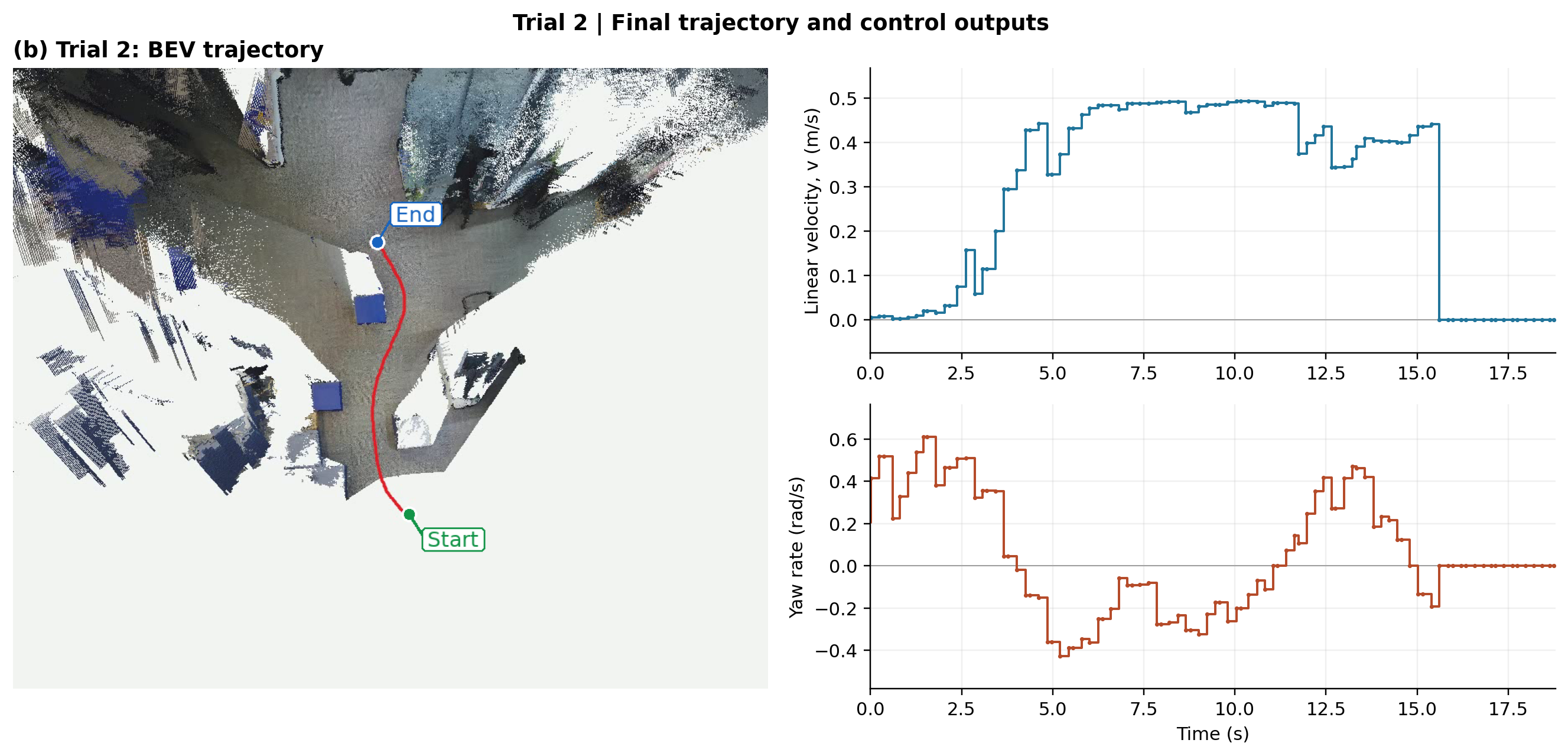}
    \caption{Trial 2: controls}
  \end{subfigure}
  \par\vspace{6pt}
  \begin{subfigure}[t]{0.24\textwidth}
    \centering
    \includegraphics[width=\linewidth]{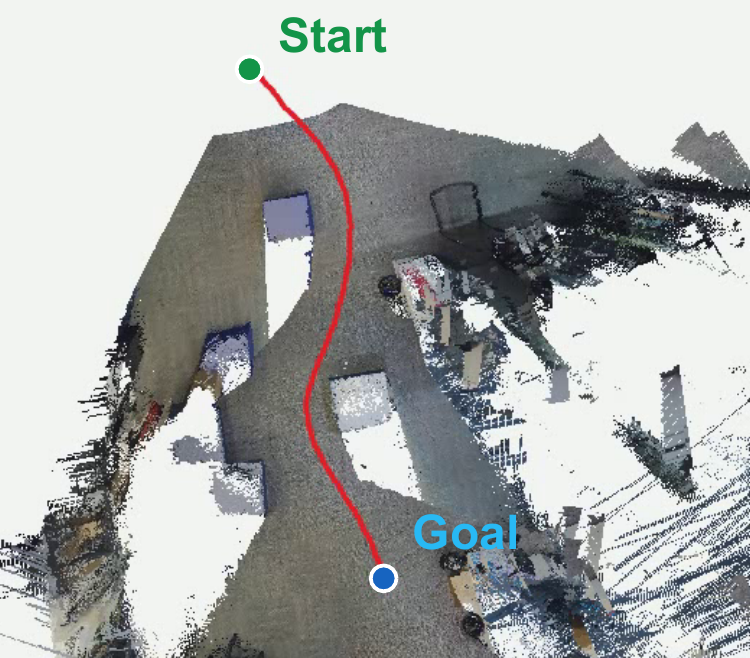}
    \caption{Trial 3: trajectory}
  \end{subfigure}\hfill
  \begin{subfigure}[t]{0.24\textwidth}
    \centering
    \includegraphics[width=\linewidth,trim={434.29bp 0bp 0bp 38bp},clip]{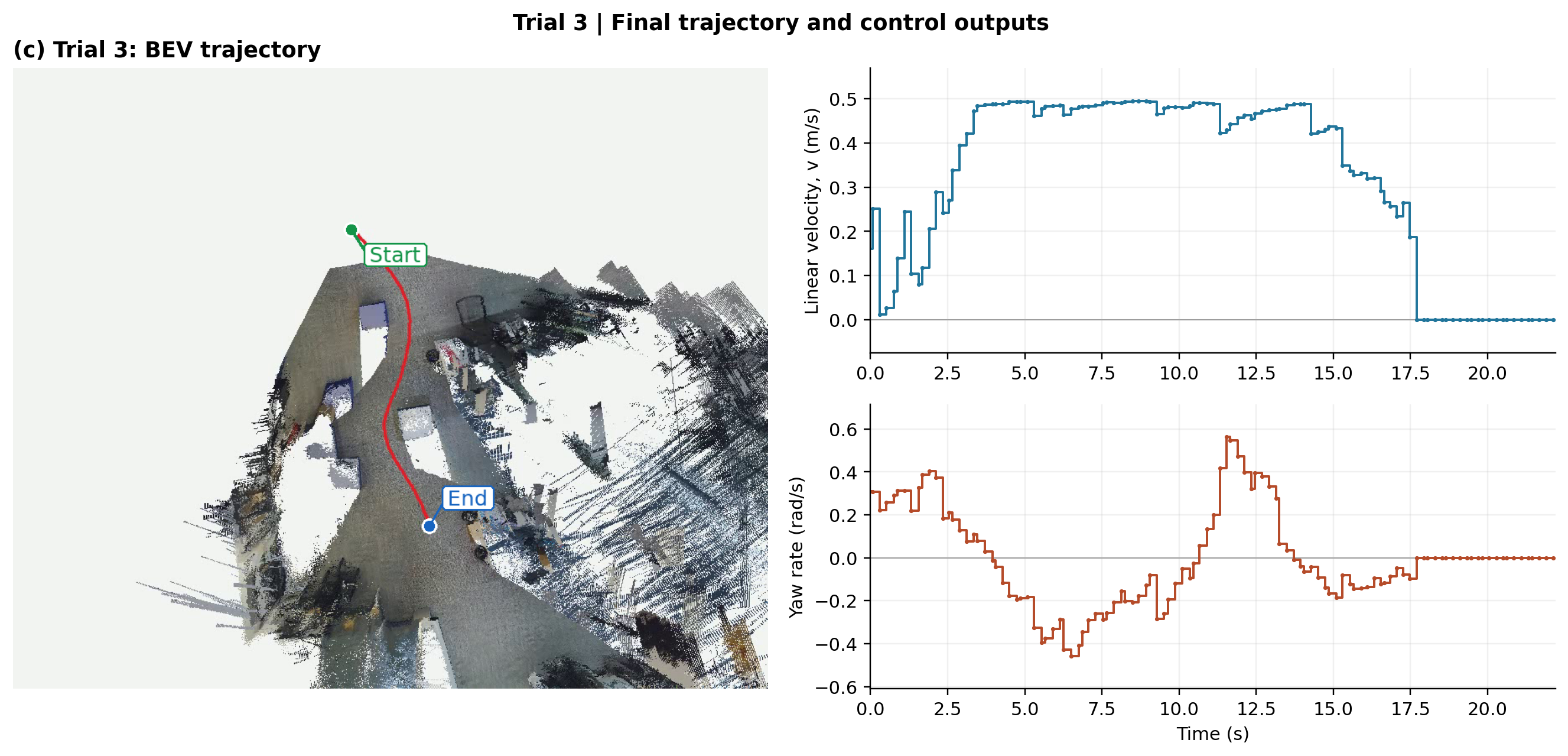}
    \caption{Trial 3: controls}
  \end{subfigure}\hfill
  \begin{subfigure}[t]{0.24\textwidth}
    \centering
    \includegraphics[width=\linewidth]{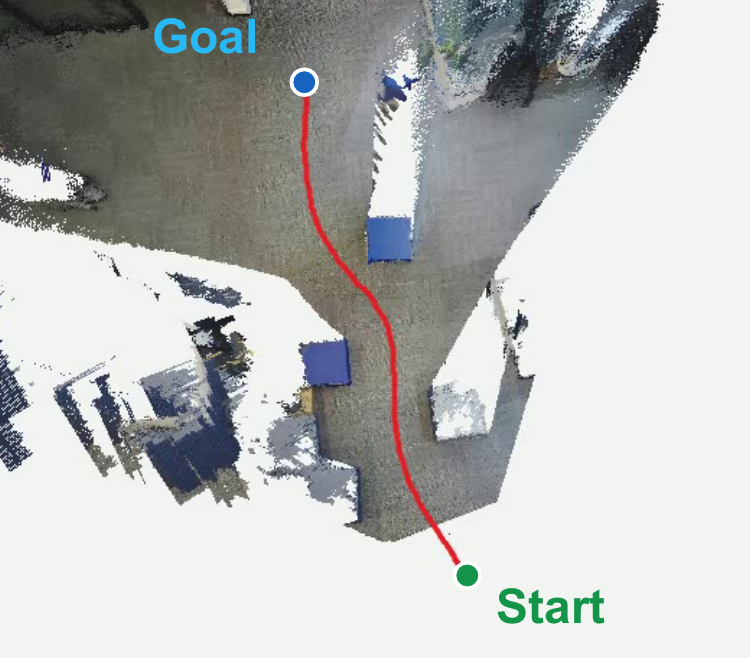}
    \caption{Trial 4: trajectory}
  \end{subfigure}\hfill
  \begin{subfigure}[t]{0.24\textwidth}
    \centering
    \includegraphics[width=\linewidth,trim={434.29bp 0bp 0bp 38bp},clip]{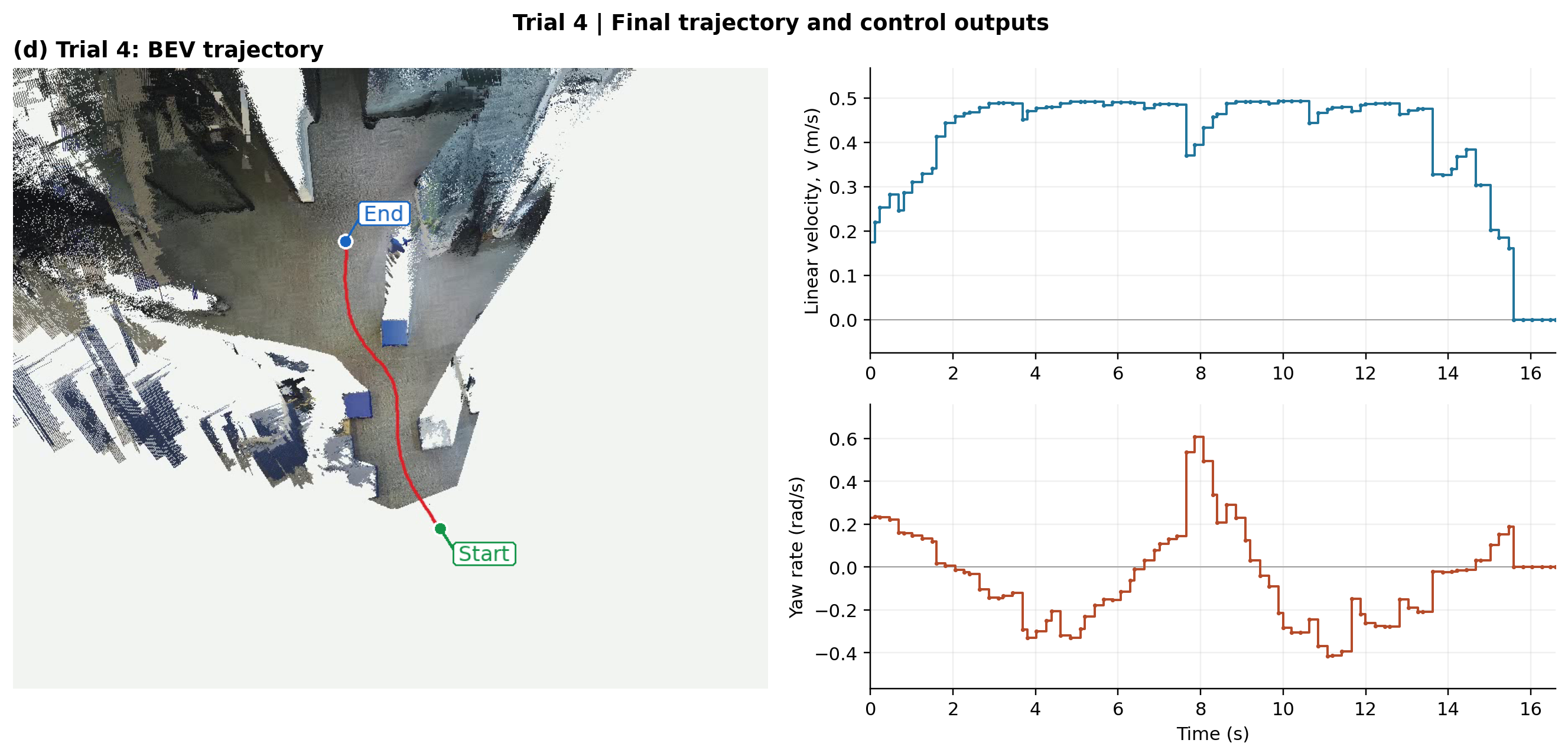}
    \caption{Trial 4: controls}
  \end{subfigure}
  \caption{\textbf{Real-world navigation on Jetson Orin NX.} Four trials pair BEV trajectories reconstructed from RGB-D observations and odometry with forward-velocity and yaw-rate commands. Green and blue markers denote Start and Goal.}
  \label{fig:real_world_trials}
\end{figure*}

\subsection{Closed-Loop Navigation in Simulation}
\label{sec:closed_loop_navigation}
We evaluate a simulated Unitree Go2 in Isaac Lab~\cite{mr_isaaclab} on 1,500 matched PointGoal episodes from the Cluttered-Easy and Cluttered-Hard splits~\cite{mr_navdp}, with 750 episodes per split. All methods use the same low-level locomotion controller and a $0.5$\,m/s forward-command limit. We compare the visual navigation policy trained through the current-state execution response predictor (Sec.~\ref{sec:predictor}) with a counterpart trained using analytic $\mathrm{SE}(2)$ integration. Both policies use causal motion history at inference. They execute three $0.2$\,s commands before replanning, switching to one command within $1$\,m of the goal. NavDP~\cite{mr_navdp}, X-NavDP~\cite{mr_xnavdp}, and iPlanner~\cite{mr_iplanner} supply waypoints to a model-predictive tracker paired with the same locomotion controller.

Each episode has up to $120$\,s to enter the $0.5$\,m goal region. We evaluate the robot's position $3$\,s after first entry, using the final recorded position if the episode ends before that time or never enters the region. We report the fraction of episodes within the region at evaluation time, the number of episodes with a collision up to that point, and the mean planar distance to the goal across all episodes.

\begin{table}[t]
  \centering
  \small
  \setlength{\tabcolsep}{2pt}
  \caption{\textbf{Closed-loop PointGoal navigation with a \(0.5\)\,m/s forward-command limit.} Each split contains 750 episodes. In-goal rate and endpoint error use the same evaluation position, with a \(3\)\,s post-entry window.}
  \label{tab:closed_loop_navigation}
  \begin{tabular}{@{}lrrr@{}}
    \toprule
    Method & In goal (\%) \(\uparrow\) & Collisions \(\downarrow\) & Error (cm) \(\downarrow\) \\
    \midrule
    \multicolumn{4}{@{}l}{\textit{Cluttered-Easy}} \\
    Ours (learned predictor) & \textbf{97.60} & \textbf{15} & \textbf{23.3} \\
    Ours (analytic \(\mathrm{SE}(2)\)) & \textbf{97.60} & \textbf{15} & 23.8 \\
    % NavDP~\cite{mr_navdp} & 68.53 & 56 & 78.8 \\
    X-NavDP~\cite{mr_xnavdp} & 97.47 & 19 & 24.3 \\
    iPlanner~\cite{mr_iplanner} & 90.67 & 68 & 74.1 \\
    NavDP~\cite{mr_navdp} & 68.53 & 56 & 78.8 \\
    
    \midrule
    \multicolumn{4}{@{}l}{\textit{Cluttered-Hard}} \\
    Ours (learned predictor) & \textbf{95.20} & \textbf{31} & \textbf{28.8} \\
    Ours (analytic \(\mathrm{SE}(2)\)) & 92.93 & 41 & 35.3 \\
    % NavDP~\cite{mr_navdp} & 56.93 & 103 & 95.0 \\
    X-NavDP~\cite{mr_xnavdp} & 94.00 & 45 & 32.9 \\
    iPlanner~\cite{mr_iplanner} & 88.27 & 97 & 70.7 \\
    NavDP~\cite{mr_navdp} & 56.93 & 103 & 95.0 \\
    \bottomrule
  \end{tabular}
\end{table}

Table~\ref{tab:closed_loop_navigation} shows that the two policy variants achieve the same in-goal rate on Easy. On Hard, the policy trained with the learned predictor improves the in-goal rate by 2.27 percentage points over its analytic counterpart, with 10 fewer collision episodes and a 6.5\,cm lower mean endpoint error.

\subsection{Real-World Navigation}
\label{sec:real_world_experiment}
We conduct real-world navigation experiments on a physical robot, with our deployed navigation model running on an NVIDIA Jetson Orin NX. The model outputs forward linear velocity $v$ and yaw rate $\omega$ for robot control. Figure~\ref{fig:real_world_trials} shows four recorded trials, pairing each final BEV trajectory with its corresponding control outputs. The trajectories are reconstructed from RGB-D observations and odometry, and green and blue markers label Start and Goal, respectively. The control panels show linear velocity in m/s and yaw rate in rad/s. Because the control logs and third-person videos have different recording start times, the time axes of the control plots may be offset from the timestamps displayed in the videos.

% 

% \section{Conclusion}
% \label{sec:conclusion}
% We trained a visual navigation policy by differentiating navigation losses through a frozen execution response predictor learned from recorded robot motion. Evaluations on simulated trajectories and Go2 recordings show that the predictor captures execution deviations missed by analytic integration. In closed-loop simulation, the policy trained with the learned predictor achieves the highest in-goal rate, the fewest collisions, and the lowest mean endpoint error on the Cluttered-Hard split. These results show how a learned model of command execution can improve navigation with an existing locomotion controller.

\section{Conclusion}
\label{sec:conclusion}
We train a visual navigation policy through a frozen, learned execution response predictor that captures deviations missed by analytic integration. In closed-loop simulation, the policy achieves the highest in-goal rate, fewest collisions, and lowest mean endpoint error on Cluttered-Hard. However, soft obstacle penalties provide no formal collision-free guarantee, and prediction errors or partial observations can still cause collisions.
% We trained a visual navigation policy by differentiating navigation losses through a frozen execution response predictor learned from recorded robot motion. Evaluations on simulated trajectories and Go2 recordings show that the predictor captures execution deviations missed by analytic integration. In closed-loop simulation, the policy trained with the learned predictor achieves the highest in-goal rate, the fewest collisions, and the lowest mean endpoint error on the Cluttered-Hard split. These results show how a learned model of command execution can improve navigation with an existing locomotion controller. Obstacle avoidance is encouraged through soft penalties on predicted motion, which provide no formal guarantee of collision-free execution. Prediction errors and partial observations can still lead to collisions.

\clearpage\section*{LLM Usage Statement}
We used OpenAI ChatGPT to assist with the development and reporting of this work. During experiment design, we used these tools to discuss model variants, formulate ablation studies, and review the settings used for comparisons. They also assisted with implementing and debugging the data processing, training, and evaluation code. During analysis, we used them to inspect experiment logs, summarize metrics across runs, and identify individual trajectories and failure cases for closer examination. For manuscript preparation, we used ChatGPT to assist with literature and citation checks, draft and revise passages, and check consistency between the method description, tables, and figures. These tools also assisted with the layout and labeling of the framework diagrams. OpenAI ImageGen was used to relight the RGB views in the teaser for visualization. The reported numerical results were computed by the evaluation code from recorded experiments. The authors are responsible for verifying the implementation, citations, and reported results, and for the interpretation of the evidence and the scientific claims in the manuscript.
% Template instruction files remain in the project but are not manuscript sections:
% \input{sec/2_formatting}
% \input{sec/3_finalcopy}
{
    \small
    \bibliographystyle{ieeenat_fullname}
    \bibliography{main}
}
\end{document}